\documentclass[letterpaper]{article} %
\usepackage[preprint]{aaai2027}  %
\usepackage[hyphens]{url}  %
\usepackage{graphicx} %
\usepackage{natbib}  %
\usepackage{caption} %
\usepackage{algorithm}
\usepackage{algorithmic}
\usepackage{multirow} 
\usepackage{subcaption}
\usepackage{booktabs}
\usepackage{amsmath}

\usepackage{newfloat}
\usepackage{listings}
\DeclareCaptionStyle{ruled}{labelfont=normalfont,labelsep=colon,strut=off} %
\floatstyle{ruled}
\newfloat{listing}{tb}{lst}{}
\floatname{listing}{Listing}

\usepackage{booktabs}

\title{Debiased Cache Hierarchy: Revealing Class Structure \\ and Source Activation in Visual Cache Models \footnote{This paper is under revision.}}
\author{
    Haijian Lai\textsuperscript{\rm 1,2} \footnote{Contact: haijian.lai@mpu.edu.mo}, Bowen Liu\textsuperscript{\rm 1,2}, Chan-Tong Lam\textsuperscript{\rm 1}, Benjamin K Ng\textsuperscript{\rm 1}, \\ João Macedo\textsuperscript{\rm 2}, Cesar A. D. Teixeira\textsuperscript{\rm 2}, Sio Kei Im \textsuperscript{\rm 3} 
}
\affiliations{
    \textsuperscript{\rm 1}FCA, \textsuperscript{\rm 3}CAI, Macao Polytechnic University, Macao SAR, China. \\
    \textsuperscript{\rm 2}CISUC, DEI, University of Coimbra, Portugal.
}

\begin{document}

\maketitle

\begin{abstract}

Cache-based classifiers are typically used as training-free flat predictors: a query retrieves evidence from a labeled visual memory bank and aggregates cached labels. We argue this view is incomplete because the same cache responses also encode how classes compete and relate under feature-space retrieval. 
These responses, which are contaminated by a global cache prior, carry directed relational evidence that flat prediction discards. We also identify source activation, where the classes act as cache sources, shifting with the retrieval sharpness. This behavior is specific to retrieval. A learned output layer has no retrieval-source rows, and scaling its temperature only rescales the fixed logits without reordering them.
We operationalize this evidence as Debiased Cache Hierarchy (DCH), a training-free framework that masks the cache-selected source class in each response, measures where the remaining cache mass is reassigned, debiases these relations against global cache priors, and clusters the result into a class hierarchy. On CIFAR-100, DCH recovers coarse class structure well beyond top-1 predictions, raw cache confidence, and direct cache-to-hierarchy baselines. On ImageNet, it is the strongest at the artifact/organism split, exceeds L2H-TURTLE on every WordNet reference, and trails only \textit{Confusion-Sim} on Living-17.
On long-tailed iNaturalist21 memory, source activation is directly visible. The starved source rows reactivate, and order, class, and phylum structure recover as retrieval sharpness increases. Therefore, full long-tailed memory supports the hierarchy at a properly chosen sharpness rather than breaking it.

\end{abstract}

\section{Introduction}

Pre-trained visual foundation models, such as DINOv2, and vision-language models, such as CLIP, provide transferable representations for downstream recognition tasks~\cite{oquab2024dinov2,radford2021learning}. Building on such representations, cache-based classifiers have become a practical paradigm for adapting pre-trained visual models under limited supervision~\cite{zhang2022tip,ding2024calibrated,bendou2025proker}.  
Instead of updating all model parameters, they store labeled examples in a visual memory bank and infer by retrieving similar features and aggregating their cached labels~\cite{zhang2022tip}. 
Cache-based adaptation is therefore attractive for rapid deployment. It is lightweight, training-free or low-training, and can be applied whenever a pre-trained feature extractor and a small labeled support set are available.

Despite this progress, most cache-based classifiers are still studied as flat predictors, and efforts have largely targeted better classification accuracy and deployment efficiency. 
However, they leave a more structural question unexplored: what class relations are implied by the cache's retrieval behavior? A cache response is not only a class score vector. It is produced by feature-space retrieval over many stored examples, and therefore may reveal relational structure that can align with semantic groupings under suitable memory conditions.
Prior work on prediction-derived hierarchies shows that flat prediction behavior can reveal meaningful class relations~\cite{bilal2017convolutional,helm2021inducing,palumbo2025logits}. 
These methods typically construct hierarchies from logits, predicted probabilities, or confusion patterns produced by trained classifiers. They are relevant to our goal because they demonstrate that hierarchical information may exist beyond top-1 predictions. 
Prediction-derived hierarchies primarily reflect the learned classifier, its calibration and training objective. In contrast, cache-response hierarchies are tied to the backbone feature space because their relations are induced by similarities between query and labeled memory features.

We propose Debiased Cache Hierarchy (DCH), a training-free framework for constructing a hierarchy from cache-response relations. 
By suppressing the cache-selected source class in each cache response and tracking where the remaining cache mass is reassigned, DCH accumulates these shifts across queries into a directed reassignment matrix. Each row describes how a source class reassigns probability mass to alternative classes when its response is masked.
DCH debiases these relations against global cache priors and constructs a hierarchy from the resulting debiased affinity. 
This exposes the relational structure hidden by top-1 prediction and raw cache confidence. 
Rather than asking what hierarchy is encoded by learned logits, DCH asks what class relations are supported by feature-space retrieval from a labeled visual memory bank. Under balanced retrieval evidence, the resulting hierarchy summarizes semantic relations expressed by the backbone feature space. We position DCH as a diagnostic of a visual memory bank's class relations rather than a replacement classifier. Its aim is to expose how retrieval organizes the stored classes, a goal distinct from improving flat prediction accuracy.
However, retrieval is not a fixed readout. As the retrieval sharpness increases from a count-dominated regime toward nearest-neighbor retrieval, the same memory bank changes which classes it selects as cache sources. Many classes are never selected as a source at the default sharpness under long-tailed memory. We show that the sharpness controls this coverage, not an intrinsic defect of imbalanced memory. Sharpening retrieval reactivates these starved source rows, so more classes contribute reassignment evidence and coarse class structure recovers. We call this behavior source activation. A logits hierarchy fixes its sources once the classifier is trained, so it has no comparable source-selection axis.
Our contributions are:
\begin{enumerate}
    \item We reframe cache responses as relational evidence rather than flat predictions, and adapt masked reassignment, introduced for classifier logits~\cite{palumbo2025logits}, to retrieval-induced cache responses with global-prior debiasing, yielding a training-free DCH framework that reveals directed class relations hidden by top-1 prediction.
    \item We characterize source activation, a retrieval-specific behavior in which cache sharpness controls which classes act as cache-selected sources. The source selection is intrinsic to memory bank retrieval. Fixed logits have no source rows, so they cannot expose it without a source-selection step.
    \item We evaluate DCH on CIFAR-100, WordNet-derived ImageNet, and iNaturalist21 case studies, showing that cache responses support meaningful hierarchical structure beyond flat accuracy.
    \item We provide protocol and robustness evidence, including bootstrap confidence intervals and an analysis of how $\gamma$ affects flat and relational objectives differently.
\end{enumerate}

\section{Related Work}

\subsection{Cache-based Classifier}
Cache-based classifiers use labeled support features as a memory bank and classify queries by feature retrieval and label aggregation. Tip-Adapter builds a key-value cache for CLIP few-shot adaptation and combines cache logits with zero-shot CLIP predictions~\cite{zhang2022tip}. Later works improve this paradigm through feature adapters, support-set extension, learnable cache blending, calibration, and kernel-based interpretations~\cite{gao2024clip,udandarao2023sus,zhang2023prompt,ding2024calibrated,bendou2025proker}.
These methods use retrieval responses as flat prediction evidence, whereas DCH uses the same cache response as relational evidence for hierarchy construction and for analyzing how cache sharpness shapes retrieval sources.

\subsection{Prediction-Derived Hierarchies}
Hierarchy induction for flat classification studies whether class relations can be recovered without manually specified taxonomies. CNN confusion patterns have been shown to exhibit hierarchical class structure~\cite{bilal2017convolutional}. Similar work induces hierarchies from flat classifier behavior, such as transforming confusion matrices into class similarities~\cite{silva2017improving}, or clustering class-conditional distributions when only leaf labels are observed~\cite{helm2021inducing}. L2H more specifically constructs hierarchies from logits by masking selected groups and measuring the reassigned predicted probabilities~\cite{palumbo2025logits}. 
Learned hierarchical clustering methods, such as TreeVAE~\cite{manduchi2023tree}, build their representation and tree jointly from raw inputs, and they do not apply to the frozen-feature memory bank setting that our method targets.
These works establish that flat prediction behavior can contain hierarchical information, but their evidence source remains classifier-output behavior, not retrieval-induced cache relations.

\section{Methods}

\subsection{Visual Cache Probabilities}
Let $\mathcal{M}=\{(x_m,y_m)\}_{m=1}^{M}$ be a labeled memory bank, where $x_m$ is the feature from a frozen pre-trained feature extractor and $y_m\in\{1,\ldots,K\}$ denotes the label of $x_m$. For a query feature $x_i$, denote its normalized feature as $u_i=x_i/\|x_i\|_2$ and the normalized memory feature as $v_m=x_m/\|x_m\|_2$. Following cache-based retrieval~\cite{zhang2022tip,zhang2023starting}, the query-memory affinity is computed as:
\begin{equation}\label{eq:aff}
A_{im}^{(\gamma)}
=
\exp\{-\gamma(1-u_i^{\top}v_m)\},
\end{equation}
where $\gamma>0$ controls the sharpness of the retrieval affinity.
The corresponding self-affinity is set to zero when training examples are used as their own queries.
The affinities are aggregated class-wise according to the memory labels:
\begin{equation}
    Z_{ic}^{(\gamma)} = \sum_{m=1}^{M} A_{im}^{(\gamma)} {\bf 1}\{y_m=c\},
\end{equation}
where $Z_{ic}^{(\gamma)}$ is the unnormalized cache response for class $c$. As $\gamma\to0$ the affinities flatten toward one, so $Z_{ic}^{(\gamma)}$ reduces to the number of items in class $c$ and the response is count-dominated. As $\gamma\to\infty$ each query concentrates on its nearest memory feature, so the response approaches nearest-neighbor retrieval.
The cache probability is obtained by row normalization:
\begin{equation}
P_{ic}^{(\gamma)}
=
\frac{Z_{ic}^{(\gamma)}}{\sum_{\ell=1}^{K}Z_{i\ell}^{(\gamma)}+\varepsilon}.
\label{eq:cache-probability}
\end{equation}
This procedure produces a row-normalized cache probability matrix without training a classifier.
The only label information used in forming this matrix is the class label stored as the value of each memory item.
For $N$ query samples, the resulting row-normalized cache probability matrix $P\in[0,1]^{N\times K}$ serves as input to subsequent hierarchy construction\footnote{$P^{(\gamma)}$ omits the superscript $\gamma$ and denotes $P$.}.

\subsection{Cache Probability Reassignment}

While a cache-based classifier uses the top-1 class for flat prediction, DCH treats the full row $P_i$ as a local class-competition profile. The cache-selected source class is exactly that prediction\footnote{Ties in Eq.~(4) are broken by the smallest class index.}:
\begin{equation}
h_i=\arg\max_{c\in\{1,\ldots,K\}} P_{ic}.
\end{equation}
Masked reassignment has been used to expose class relations from logits~\cite{palumbo2025logits}.
DCH adapts this idea to cache probabilities: after masking the cache-selected source ($h_i$), we renormalize the remaining cache probabilities:
\begin{equation}
P_{ib}^{\setminus h_i}
=
\frac{P_{ib}{\bf 1}\{b\neq h_i\}}
{\sum_{\ell\neq h_i}P_{i\ell}+\varepsilon},
\end{equation}
where $P_i^{\setminus h_i}$ denotes the cache probability vector after masking entry $h_i$ and renormalizing the remaining mass.
Aggregating the masked responses by their cache-selected source:
\begin{equation} 
Q_{ab} = 
\frac{1}{\max(n_a,1)} \sum_{i:h_i=a} P_{ib}^{\setminus h_i}, 
n_a=\sum_i{\bf 1}\{h_i=a\},
\label{eq:directed-q}
\end{equation}
where the diagonal is zero by construction because each source class is masked before aggregation.
$Q_{ab}$ measures how much probability mass flows from class $a$ to class $b$ after removing $a$ from the competition. We call a class with $n_a>0$ an \emph{active source row}, and we report the \emph{empty source-row percentage}, the fraction of classes that are never selected as a cache-selected source. An empty row ($n_a=0$) contributes no outgoing reassignment evidence before debiasing or linkage is applied. The empty source-row percentage is an analysis diagnostic of the cache's $\gamma$ setting, not part of the hierarchy construction output. As shown later, it is controlled by the retrieval sharpness $\gamma$ rather than being a universal property of imbalanced memory.

\subsection{Debiased Cache Hierarchy}
\begin{figure*}[t]
    \centering
    \includegraphics[width=0.95\textwidth]{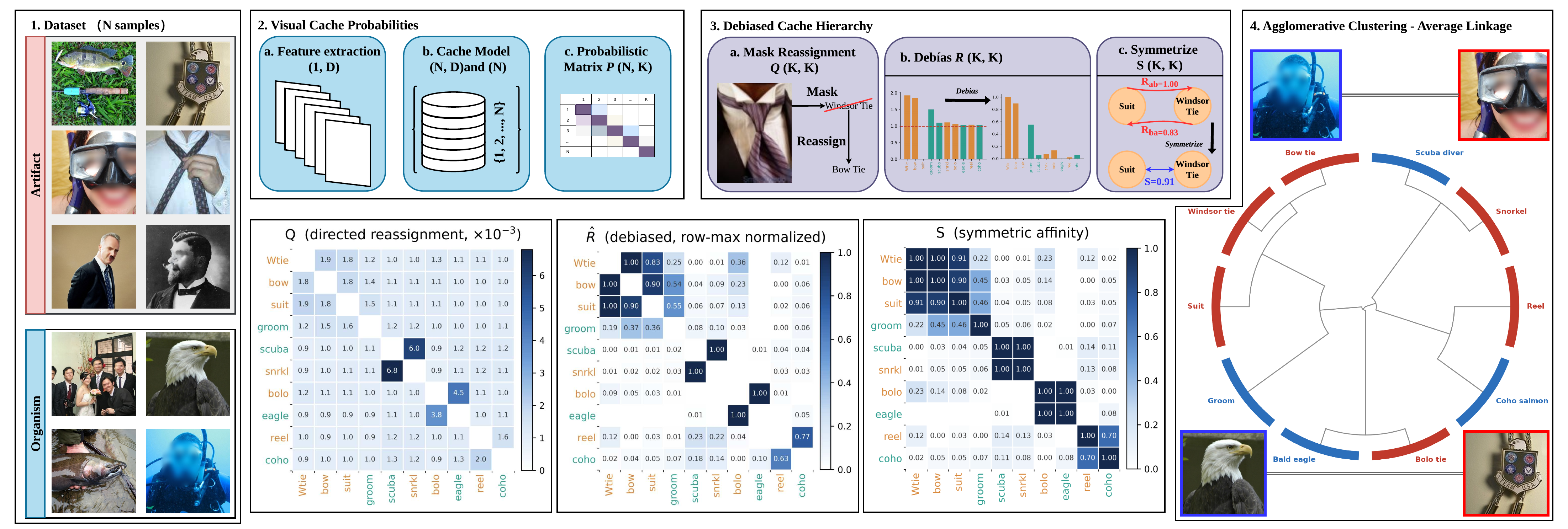}
    \caption{DCH overview. The top row traces the pipeline from a labeled dataset to the cache probability matrix $P$, then through masked reassignment, debiasing, and symmetrization into $Q$, $\widehat{R}$, and $S$, and finally average-linkage clustering into a class tree. The bottom row visualizes this $Q$, $\widehat{R}$, and $S$ process and the dendrogram clustered from $S$. *These examples are taken from ImageNet and contain human faces. For privacy, the faces in the figure are blurred, whereas we used the original, unblurred images in our experiments.}
    \label{fig:dch-pipeline}
\end{figure*}

Although $Q$ captures masked reassignment patterns, it can still be dominated by globally preferred cache targets. 
A large $Q_{ab}$ may reflect the global popularity of target class $b$ rather than a source-specific relation $a \rightarrow b$. 
To account for this global target bias, DCH compares each target class against its global cache prior ($\pi_b$), defined as the average cache probability assigned to class $b$ over all query samples:
\begin{equation}
\pi_b=\frac{1}{N}\sum_{i=1}^{N}P_{ib}.
\label{eq:cache-prior}
\end{equation}
We then compute a positive residual ($R_{ab}$) by removing this global cache prior and normalize the resulting residual ($\widehat{R}_{ab}$) relation within each source row:

\begin{equation}\label{eq:row-max}
\begin{array}{ll}
R_{ab} = \left\{
\begin{array}{ll}
Q_{ab} - \pi_b, & Q_{ab} > \pi_b, \\
0, & Q_{ab} \le \pi_b.
\end{array}
\right. \\

\widehat{R}_{ab} = \left\{
\begin{array}{ll}
R_{ab} / \max_\ell R_{a\ell}, & \max_\ell R_{a\ell} > 0, \\
0, & \max_\ell R_{a\ell} = 0.
\end{array}
\right.
\end{array}
\end{equation}
A directed relation $a\rightarrow b$ is retained when class $b$ receives more reassigned cache probability from source $a$ than expected from its global cache prior. Subtracting the prior is the standard Added Value association measure~\cite{tan2002selecting}, the difference between a target's reassigned mass and its global prior, applied here to source-masked cache reassignment.\footnote{Eq.~\ref{eq:row-max} is an approximation: $\pi_b$ is computed without masking the source class.} The max normalization then removes source-wise scale differences while preserving relative target preference of each source row.\footnote{Row-max normalization preserves order within a row but changes relative strengths across rows.}
This yields the debiased directional relation matrix. Agglomerative hierarchical clustering requires a symmetric class affinity, so we symmetrize $\widehat{R}$ by averaging both directions:
\begin{equation} 
S_{ab} = \frac{1}{2}\left(\widehat{R}_{ab}+\widehat{R}_{ba}\right), 
\qquad 
S_{aa}=1. 
\label{eq:sym-affinity} 
\end{equation}
We then define the average-linkage dissimilarity as $D_{ab}=\max(1-S_{ab},0)$ for $a\neq b$ and $D_{aa}=0$.\footnote{Step~7 of Algorithm~\ref{alg:dch}, omitted here, changes dendrogram heights but not the merge order.}
Average linkage is applied to $D$ to obtain a dendrogram over the $K$ leaf classes. 
Overall, DCH proceeds in three stages, summarized by Algorithm~\ref{alg:dch} for Eqs.~\ref{eq:aff}-\ref{eq:sym-affinity} and visualized in Figure~\ref{fig:dch-pipeline}. 
DCH's output is not a new classifier, but a hierarchy summarizing inter-class reassignment patterns in cache probabilities.

\begin{algorithm}[t]
\caption{Debiased Cache Hierarchy (DCH)}
\label{alg:dch}
\begin{algorithmic}[1]
\REQUIRE frozen features for $N$ queries and a labeled memory bank with labels in $\{1,\dots,K\}$; sharpness $\gamma$; $\varepsilon=10^{-12}$
\STATE affinities $A^{(\gamma)}$ by Eq.~\ref{eq:aff} (self-affinity set to $0$); aggregate to $Z^{(\gamma)}$; row-normalize to $P$ (Eq.~\ref{eq:cache-probability})
\STATE cache-selected source $h_i\gets\arg\max_c P_{ic}$ for each query $i$
\STATE mask entry $h_i$ and renormalize to get $P^{\setminus h_i}$
\STATE directed reassignment matrix $Q$ by Eq.~\ref{eq:directed-q} ($Q_{aa}=0$); global cache prior $\pi_b\gets\frac1N\sum_i P_{ib}$
\STATE residual $R_{ab}\gets(Q_{ab}-\pi_b)_+$; max-normalize $\widehat{R}_{ab}\gets R_{ab}/\max_\ell R_{a\ell}$ (set $0$ if the row max is $0$)
\STATE symmetrize $S_{ab}\gets\tfrac12(\widehat{R}_{ab}+\widehat{R}_{ba})$, $S_{aa}=1$
\STATE $m\gets\max_{a\neq b}S_{ab}$; \textbf{if} $m>\varepsilon$ \textbf{then} $S_{ab}\gets S_{ab}/m$ for $a\neq b$
\STATE $D_{ab}\gets\max(1-S_{ab},0)$ for $a\neq b$, $D_{aa}=0$
\STATE dendrogram $\gets$ \textit{scipy} average linkage on \textit{squareform}$(D)$
\ENSURE dendrogram over the $K$ leaf classes
\end{algorithmic}
\end{algorithm}

\section{Experiments}
All experiments were conducted with 8 NVIDIA RTX 5880 GPUs (48GB). DINOv2 and CLIP-ViT/L14 are utilized via \textit{torch.hub} and \textit{OpenAI/CLIP}, respectively. All datasets (i.e., CIFAR-100~\cite{krizhevsky2009learning}, ImageNet1K~\cite{imagenet15russakovsky}, Food-101~\cite{bossard14}, and iNaturalist21~\cite{van2021benchmarking}) follow the default formats provided by \textit{torchvision}, and CUB-200~\cite{welinder_branson_mita_wah_schroff_belongie_perona_2010} are processed similarly. 
We use the Dendrogram Purity (DP) from~\cite{kobren2017hierarchical} to evaluate the hierarchy, together with three standard clustering metrics, Hungarian accuracy (ACC), Normalized Mutual Information (NMI), and Adjusted Rand Index (ARI).

Every headline hierarchy number uses the fixed reporting sharpness $\gamma{=}5$, never selected on superclass, WordNet, or taxonomy labels. This is the standard cache-retrieval sharpness of training-free cache classifiers~\cite{zhang2022tip,zhang2023starting}, not a hierarchy-specific choice. We choose the flat-tuned $\gamma{=}21$ (CIFAR-100 leaf cut) and $\gamma{=}50$ (iNaturalist21) by held-out flat cache accuracy and show them only to illustrate that flat and hierarchy objectives diverge. Across the full CIFAR-100 $\gamma$ sweep, the $K{=}20$ coarse NMI stays within $[0.768, 0.814]$, and $\gamma{=}5$ even trails the sweep-best $\gamma{=}3$. The reported coarse hierarchy is therefore sharpness-insensitive and not optimized against any taxonomy reference.

\subsection{Controlled Cache-Response Hierarchy Recovery}

We isolate where the hierarchy signal originates with controlled baselines. We evaluate hierarchy recovery on CIFAR-100, whose official superclass mapping is a clean fine-to-coarse reference.

\subsubsection{Baselines and Variants.}
We compare DCH with baselines constructed from the same frozen features and labeled memory bank. 
Cache-response baselines operate on the same cache probability matrix $P$ as DCH, while feature-level baselines use the same frozen class features. 

\paragraph{L2H-like:} 
We first test whether a hierarchy can be obtained by directly applying \textit{L2H}~\cite{palumbo2025logits} to cache probabilities.
We denote by \textit{Cache-L2H(P)} the baseline using the raw cache probability $P$, and by \textit{Cache-L2H($\log P$)} the log-transformed variant using \(\log(P+\varepsilon)\).

\paragraph{Debiasing variant:}
We include \textit{Raw} Reassignment, which applies average linkage to the symmetrized version of $Q$ before subtracting the global cache prior (i.e., without Eqs. \ref{eq:cache-prior}-\ref{eq:row-max} during the procedure).
We also include \textit{Log-Lift} Reassignment \cite{bullinaria2007extracting}, which replaces the subtractive residual of Eq. \ref{eq:row-max} with
\begin{equation}
    L_{ab}=\left(\log\frac{Q_{ab}+\varepsilon}{\pi_b+\varepsilon}\right)_+ .
\end{equation}

\paragraph{Feature or Confusion:}
\textit{Centroid Linkage} clusters normalized class-mean features using cosine average linkage, \textit{Confusion-Cache} builds a hierarchy from the confusion matrix of a cache-based classifier, and \textit{Confusion-Centroid} combines flat prediction confusion with class centroids.
\textit{Confusion-Sim} applies the confusion-to-similarity construction of \citet{silva2017improving} to the flat cache predictions.

\subsubsection{CIFAR-100 Coarse Hierarchy Recovery.}

\begin{table}[t]
\centering
\small{
\begin{tabular}{lccc}
\hline
\hline
Method & NMI ($\uparrow$) & ARI ($\uparrow$) & DP ($\uparrow$)\\
\hline
\textit{Cache-L2H} ($P$) & 0.386 & 0.041 & 0.342 \\
\textit{Cache-L2H} ($\log P$) & 0.377 & 0.036 & 0.327 \\
\textit{Raw} & 0.748 & 0.453 & 0.650 \\
\textit{Log-Lift} & 0.757 & 0.501 & 0.681 \\
\textit{Centroid Linkage} & 0.424 & 0.045 & 0.558 \\
\textit{Confusion-Cache} & 0.743 & 0.471 & 0.648 \\
\textit{Confusion-Centroid} & 0.771 & 0.525 & 0.633 \\
\textit{Confusion-Sim} & 0.754 & 0.507 & 0.632 \\
DCH & \textbf{0.805}\ & \textbf{0.631} & \textbf{0.727} \\
\hline
\hline
\end{tabular}
}
\caption{CIFAR-100 hierarchy recovery at the official coarse cut (K=20), evaluated with coarse-level metrics. DP is a whole-tree property, independent of the cut. The DCH $K{=}20$ NMI has a $95\%$ bootstrap interval of $[0.788, 0.811]$ over train-query resamples ($B{=}1000$), above the strongest controlled baseline (Confusion-Centroid, $0.771$) and the logits reference L2H-TURTLE ($0.774$, Table~\ref{tab:l2hdch-cifar}).}
\label{tab:cifar-main}
\end{table}

Table~\ref{tab:cifar-main} reports CIFAR-100 hierarchy recovery at the official $K=20$ cut, with all metrics scored against the CIFAR-100 fine-to-coarse mapping.
The weak \textit{Cache-L2H} baselines show that cache probabilities cannot be treated as logits for an off-the-shelf hierarchy-construction procedure. \textit{Raw} Reassignment is far stronger, so masking the cache-selected source and tracking where the remaining cache mass moves already exposes useful class relations. Both DCH and \textit{Log-Lift} improve further by correcting for the global cache prior, confirming that this correction matters, though \textit{Log-Lift} still trails DCH. Among the remaining baselines, \textit{Centroid Linkage} is weakest, indicating class-mean geometry alone is insufficient,
while \textit{Confusion-Cache}, \textit{Confusion-Centroid}, and the external \textit{Confusion-Sim} method of \citet{silva2017improving} recover non-trivial superclass structure yet remain below DCH. Together these results support the central design of DCH. Useful hierarchy emerges when cache responses are read through masked reassignment and then debiased against global cache priors, not from raw cache confidence, flat confusion, or feature-centroid similarity.

Table~\ref{tab:ablation} isolates each component and the linkage choice at $\gamma=5$. Clustering the raw cache probability matrix $P$ recovers little, so the relational signal is not directly readable from cache confidence. Masked reassignment is the dominant gain, and subtractive debiasing against the global cache prior, with per-row normalization, adds a further step to the reported $0.805$ NMI. Therefore, masked reassignment and subtractive debiasing are the two cache-specific steps that separate DCH from a direct logits-to-hierarchy transfer, and the bottom of Figure~\ref{fig:dch-pipeline} visualizes the debiasing step. With this affinity fixed and only the linkage varied, average linkage gives the best NMI and ARI and trails Ward only marginally on ACC, which supports using it as the clustering rule.

\begin{table}[t]
\centering
\small
\setlength{\tabcolsep}{4pt}
\begin{tabular}{lccc}
\hline
\hline
Variant & NMI & ARI & ACC \\
\hline
Direct $P$ (no masking) & 0.294 & 0.017 & 0.131 \\
\quad+ masking only (\textit{Raw}) & 0.748 & 0.453 & 0.563 \\
\quad+ masking, log-lift (\textit{Log-Lift}) & 0.757 & 0.501 & 0.544 \\
\quad+ masking, no row normalization & 0.762 & 0.524 & 0.572 \\
\quad+ masking + debiasing (\textbf{DCH}) & \textbf{0.805} & \textbf{0.631} & \textbf{0.695} \\
\hline
Linkage of \textbf{DCH} & & &\\
\hline
\quad w/. average   & \textbf{0.805} & \textbf{0.631} & 0.695 \\
\quad w/. ward      & 0.792 & 0.616 & \textbf{0.704} \\
\quad w/. complete  & 0.771 & 0.572 & 0.658 \\
\quad w/. single    & 0.756 & 0.524 & 0.591 \\
\quad w/. spectral  & 0.766 & 0.562 & 0.681 \\
\hline
\hline
\end{tabular}
\caption{DCH ablation on CIFAR-100 at the coarse cut under $K{=}20$ via $\gamma{=}5$. The upper block adds one component at a time, from clustering the raw cache matrix $P$ through masked reassignment to subtractive debiasing. The lower block holds the debiased affinity fixed and varies only the linkage, where spectral is a flat partitioner rather than a hierarchical linkage.}
\label{tab:ablation}
\end{table}

\subsubsection{Comparison to Logits-Based Hierarchy.}

Table~\ref{tab:l2hdch-cifar} compares DCH with L2H-TURTLE on CIFAR-100, where TURTLE learns class structure by maximizing margins in visual foundational model representations \cite{gadetsky2024let}. L2H-TURTLE serves as our logits-side reference, building its hierarchy from TURTLE's logits and not from cache responses.
At the official coarse $K{=}20$ cut, DCH ($\gamma{=}5$) is stronger on the hierarchy metrics, while coarse-cut ACC overlaps L2H-TURTLE within uncertainty. A train-query bootstrap confirms this $K{=}20$ NMI gain is not an artifact of a single query draw. The Table~\ref{tab:cifar-main} caption reports the interval. The $K{=}100$ columns have a different role. They measure leaf/flat sample-level quality from the corresponding tree, and are not the additional coarse hierarchy recovery. 
Although the sharpness with $\gamma{=}5$ tree is the standard for DCH, we also report the flat-tuned DCH variant which improves the leaf-level columns, where flat and coarse hierarchy quality separate cleanly once the sharpness is reported.

\begin{table}[t]
\centering
\small
\setlength{\tabcolsep}{2.3pt}
\small{
\begin{tabular}{lccccc}
\hline
\hline
& \multicolumn{2}{c}{L2H-TURTLE} & \multicolumn{2}{c}{DCH ($\gamma{=}5$)} & DCH-tuned \\
\cline{2-3}\cline{4-5}\cline{6-6}
& \rule{0pt}{2ex}$K{=}20$ & $K{=}100$ & $K{=}20$ & $K{=}100$ & $K{=}100$ \\
\hline
NMI & $0.774\pm.005$ & $0.915\pm.003$ & \textbf{0.805} & 0.911 & \textbf{0.923} \\
ARI & $0.586\pm.009$ & $0.827\pm.007$ & \textbf{0.631} & 0.822 & \textbf{0.852} \\
ACC & $\mathbf{0.699\pm.026}$ & $0.891\pm.005$ & 0.695 & 0.903 & \textbf{0.921} \\
DP  & $0.615\pm.013$ & $0.615\pm.013$ & \multicolumn{2}{c}{\textbf{0.727}} & 0.706 \\
\hline
\hline
\end{tabular}
}
\caption{Comparison with L2H-TURTLE on CIFAR-100. 
DCH-tuned with $\gamma{=}21$ is selected by held-out flat cache leaf accuracy.
$K{=}20$ measures coarse hierarchy recovery, and $K{=}100$ reflects leaf/flat sample-level quality from the same tree. L2H-TURTLE is mean$\pm$std over five seeds.}
\label{tab:l2hdch-cifar}
\end{table}

\subsection{Source Activation on Long-Tailed Memory}

iNaturalist21 tests DCH in a highly long-tailed memory bank~\cite{liu2019large,Kang2020Decoupling}. We work at the family level and use order, class, and phylum as the main taxonomy references. 
Kingdom is kept out of the main conclusions because its $K{=}3$ cut is brittle under this protocol.
We compare capped memories with at most 300 or 1000 samples per family, denoted mpf300 and mpf1000, against full memory with all available training samples. DINOv2 and CLIP cache probabilities are averaged in probability space.

\subsubsection{Source Activation under Cache Sharpness.}
Recall that a class contributes a source row only when at least one query selects it as a cache-selected source. The empty source-row percentage is then a cache-specific diagnostic of the retrieval regime, separate from the hierarchy-quality metrics.
The set of active source rows is controlled by the sharpness $\gamma$, through the same $\gamma\to0$ count-dominated and $\gamma\to\infty$ nearest-neighbor limits of the cache response described in the method. Low $\gamma$ leaves many families without a top-1 source, while increasing $\gamma$ localizes retrieval, reactivates source rows, and improves cut-level taxonomy recovery.

\begin{figure}[t]
\centering
\includegraphics[width=0.95\linewidth]{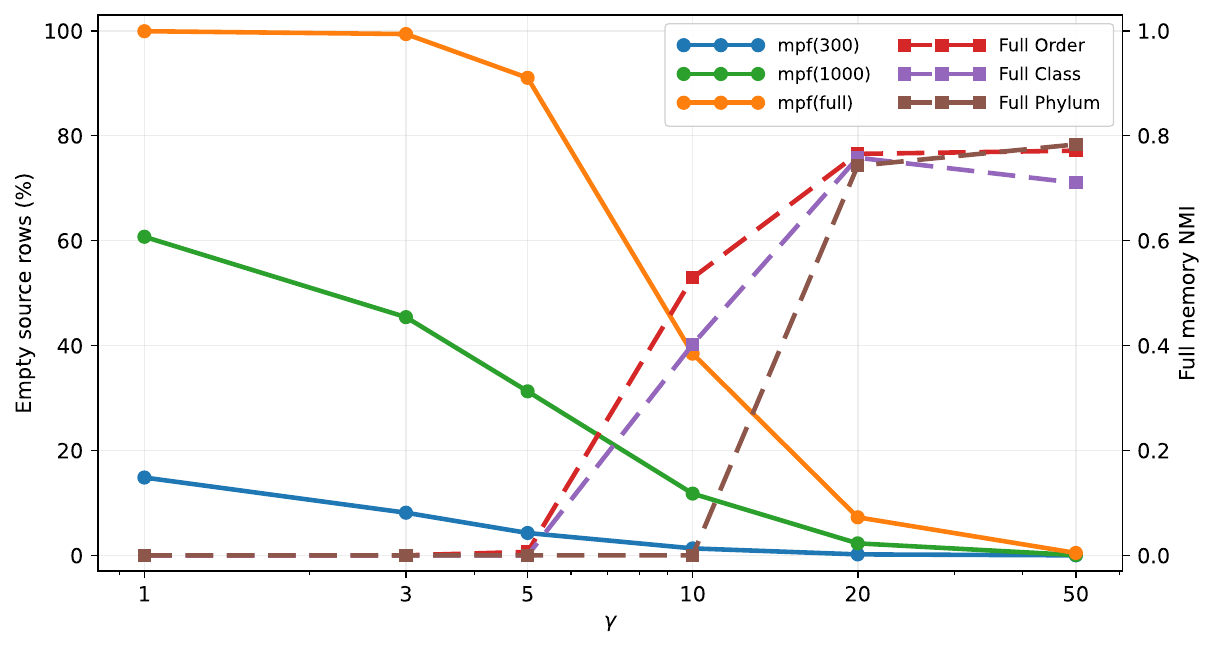}
\caption{Source activation and cut-level recovery on iNaturalist21. As $\gamma$ increases, the empty source-row percentage falls toward zero across the mpf300, mpf1000, and full-memory regimes (solid lines), while full-memory order, class, and phylum NMI rise at different $\gamma$ (dashed lines).}
\label{fig:source-activation}
\end{figure}

Figure~\ref{fig:source-activation} traces this process. As cache sharpness $\gamma$ increases, the fraction of empty source rows falls toward zero, while order, class, and phylum NMI rise at different sharpness values. Source activation determines which classes can contribute directed reassignment evidence, and each reference cut is still read from the linkage structure over the debiased matrix, so coarser levels become reliable only once enough sources activate to populate them. Therefore, a flat and then rising trend marks when each cut first becomes populated, while the underlying source-activation curve stays smooth. Table~\ref{tab:inat-sweep} reports this across the three memory regimes, where at the default $\gamma{=}5$ the empty-row percentage rises with memory size, so full memory stays starved while capped memories are already active.

\begin{table}[t]
\centering
\small
\setlength{\tabcolsep}{3.5pt}
\begin{tabular}{llccccc}
\hline
\hline
\multirow{2}{*}{Regime} & \multirow{2}{*}{$\gamma$} & \multirow{2}{*}{Empty (\%)} & \multicolumn{4}{c}{NMI} \\ \cline{4-7}
 &  &  & \rule{0pt}{2ex}Flat & Order & Class & Phylum \\
\hline
mpf300  & 5  & 4.3  & 0.551 & 0.698 & 0.703 & 0.696 \\
mpf1000 & 5  & 31.3 & 0.606 & 0.642 & 0.647 & 0.710 \\
full    & 5  & 91.0 & 0.277 & 0.007 & 0.000 & 0.000 \\
\hline
mpf300  & 50 & 0.0  & 0.757 & 0.732 & 0.667 & 0.664 \\
mpf1000 & 50 & 0.1  & 0.811 & 0.743 & 0.703 & 0.710 \\
full    & 50 & 0.5  & 0.858 & 0.771 & 0.710 & 0.783 \\
\hline
\hline
\end{tabular}
\caption{iNaturalist21 source activation across memory regimes, where Empty is the percentage of source rows with no selected query. At the default $\gamma{=}5$ source activation depends on memory size, so full memory leaves most rows empty while capped memories are already active. By $\gamma{=}50$ every regime activates and the taxonomy levels recover.}
\label{tab:inat-sweep}
\end{table}

At sharpness $\gamma{=}50$, full memory is not intrinsically worse under long-tail imbalance, neither for flat cache recovery nor for order/phylum recovery among the three regimes, with the empty source-row percentage at most 0.5\%. The $\gamma{=}50$ audit weights every family equally, so tail families are not averaged away by their small sample counts, and it shows no tail-family degradation. We refer to the piling of reassigned mass onto a few head target classes as \emph{target-side concentration}, which is an auxiliary cache-competition diagnostic and not the main hierarchy-quality mechanism.

\subsubsection{Controlled Comparison with Logits-Based Hierarchies.}
Although the source-activation sweep shows how cache sharpness changes the retrieval regime, the controlled comparison asks whether the resulting cache hierarchy is competitive with logits-based hierarchy baselines under the same memory setting. Table~\ref{tab:inat-mpf300-l2h} reports a compact comparison on mpf300 using the same reliable taxonomy cuts as above.
\begin{table}[t]
\centering
\small
\begin{tabular}{lcccc}
\toprule
\hline
\multirow{2}{*}{Method} & \multirow{2}{*}{$\gamma$} & \multicolumn{3}{c}{NMI} \\ \cline{3-5}
 &   & \rule{0pt}{2.1ex}Order & Class & Phylum \\
\midrule
L2H-TURTLE & -- & $0.545$ & $0.605$ & $0.579$ \\
TURTLE level-specific & -- & $0.532$ & $0.551$ & $0.586$ \\
DCH & 5  & 0.698 & $\mathbf{0.703}$ & $\mathbf{0.696}$ \\
DCH-tuned & 50 & $\mathbf{0.732}$ & $0.667$ & $0.664$ \\
\hline
\bottomrule
\end{tabular}
\caption{Controlled mpf300 comparison on iNaturalist21. L2H-TURTLE and TURTLE level-specific are five-seed means (L2H-TURTLE seed std $0.019/0.007/0.028$ for order/class/phylum). DCH rows are deterministic single values without seed variation. DCH is tuned with $\gamma{=}50$ being selected by held-out flat cache accuracy and illustrates that flat-optimal sharpness is not consistently hierarchy-optimal at every granularity.}
\label{tab:inat-mpf300-l2h}
\end{table}

DCH outperforms the logits-based hierarchy baselines on the reliable taxonomy levels at the sharpness $\gamma{=}5$. 
Across order, class, and phylum, this margin over L2H-TURTLE is roughly $0.10-0.15$ NMI and exceeds the five-seed spread of L2H-TURTLE many times over, so the advantage on long-tailed memory is robust to seed variation.
The flat-selected $\gamma{=}50$ row improves order-level NMI but lowers class and phylum NMI relative to $\gamma{=}5$, reinforcing that flat prediction quality and hierarchy quality are distinct objectives. Cache sharpness changes both the available source evidence and the granularity at which the hierarchy is most reliable.

\begin{table*}[t]
\centering
\footnotesize
\setlength{\tabcolsep}{5pt}
\begin{tabular}{lcccccc}
\hline
\hline
Method & Art/Org & Entity-13 & Entity-30 & Living-17 & Nonliving-26 & Bird \\
\hline
L2H-TURTLE    & 0.697 & 0.656 & 0.735 & 0.894 & 0.765 & 0.535 \\
\textit{Confusion-Sim} & 0.104 & 0.544 & 0.791 & \textbf{0.945} & 0.786 & 0.666 \\
\textbf{DCH}  & \textbf{0.930} & \textbf{0.672} & \textbf{0.803} & 0.916 & \textbf{0.807} & \textbf{0.691} \\
\hline
DCH score decomposition & & & & & & \\
\hline
Raw $q$ (no norm, no debias)     & 0.004 & 0.690 & 0.724 & 0.960 & 0.808 & 0.792 \\
\quad$+$ row-max norm only        & 0.005 & 0.119 & 0.404 & 0.739 & 0.644 & 0.440 \\
\quad$+$ global-prior debias only & 0.863 & 0.739 & 0.798 & 0.960 & 0.810 & 0.663 \\
\quad$+$ both (\textbf{DCH})       & 0.930 & 0.672 & 0.803 & 0.916 & 0.807 & 0.691 \\
\hline
\hline
\end{tabular}
\caption{ImageNet-1K NMI against six WordNet-derived references. The upper block compares DCH with two published hierarchy baselines, L2H-TURTLE and \textit{Confusion-Sim}. The lower block decomposes the DCH score into its two operations, per-source row-max normalization and global-prior debiasing. Row-max normalization alone lowers the homogeneous animal references (for example Living-17, $0.960$ to $0.739$), while global-prior debiasing alone leaves them unchanged and lifts the coarse artifact/organism split from $0.004$ to $0.863$.}
\label{tab:imagenet-nmi}
\end{table*}

\subsection{ImageNet Semantic Case Studies}

ImageNet-1K provides no official superclass from fine labels. Each class maps to a WordNet synset, but depth-based WordNet cuts are highly imbalanced and not a clean supervised hierarchical recovery benchmark. 
We build a DCH hierarchy over all $1000$ classes without WordNet information.
WordNet serves as the evaluation target at three scales: the artifact/organism split, four balanced BREEDS superclass sets~\cite{santurkarbreeds}, and the bird subtree.
Each reference labels only a subset of the 1000 classes, and we score on that subset alone. The score is the NMI between the DCH clustering and the reference labels. The artifact/organism reference is a two-way partition over the 932 classes that WordNet assigns cleanly to artifact or organism, excluding the 68 ambiguous classes from the reference rather than forcing them onto either side. 
For every reference, we evaluate the same DCH tree by restricting it to the labeled leaves, cutting that induced subtree into $K$ clusters at the reference granularity, and computing NMI against the reference labels. 
We use this induced-subtree cut rather than cutting the full 1000-leaf tree, whose $K$-way cut would score the labeled leaves against clusters largely defined by unlabeled ones. 

Every method in Table~\ref{tab:imagenet-nmi} is scored under this identical protocol.
Table~\ref{tab:imagenet-nmi} compares DCH with two published hierarchy baselines: L2H-TURTLE and the \textit{Confusion-Sim}. DCH leads on five of the six references and is decisive at the coarse artifact/organism split, reaching $0.930$ where \textit{Confusion-Sim} falls to $0.104$. \textit{Confusion-Sim} cannot recover the top of the tree, since that split is impacted by a few globally preferred retrieval targets that only prior-debiasing removes. The exception is Living-17, where DCH trails \textit{Confusion-Sim} ($0.916$ against $0.945$) while still exceeding L2H-TURTLE. A bootstrap over evaluation samples ($B{=}100$) separates DCH from L2H-TURTLE with non-overlapping $95\%$ intervals at all six references. 
The lower block of Table~\ref{tab:imagenet-nmi} decomposes the DCH score. Each source class reassigns its remaining cache mass across the others, and that reassignment carries both a shape (which classes receive it) and a magnitude (how strong it is overall). Each source row is then divided by its largest entry under per-source row-max normalization, which keeps the shape and discards the magnitude. The Raw variant keeps the magnitude. Raw therefore leads DCH on the homogeneous fine-grained subtrees where that magnitude already separates the superclasses, Entity-13 ($0.690$ against $0.672$), Living-17 ($0.960$ against $0.916$), Bird ($0.792$ against $0.691$), and Nonliving-26 ($0.808$ against $0.807$), while debiasing and normalization together expose the coarse cross-domain structure that Raw misses, at artifact/organism and Entity-30.\footnote{In Table~\ref{tab:imagenet-nmi}, the Living-17 loss arises from row-max normalization, and the Bird loss from debiasing.} DCH keeps the normalization to make source classes comparable when some are retrieved far more often than others across a 1000-class memory, trading magnitude for comparability. This is a deliberate choice, not a uniform improvement over the simpler reassignment. Comparability therefore helps only where this unevenness hides coarse cross-domain structure, exactly as the mechanism predicts.

The recovered hierarchy reflects this geometrically. Organisms and artifacts fall into two coherent arcs, with only a small number of labeled classes on the wrong side. These crossings are interpretable. Snorkel, for example, is an artifact but lands inside the organism arc and merges early with its nearest tree neighbor, scuba diver, consistent with visual similarity rather than the WordNet artifact/organism boundary alone. While the L2H present a similar structure from a trained ImageNet classifier~\cite{palumbo2025logits}, DCH recovers it from labeled cache retrieval alone.

\subsection{Per-Class Cache-Reliability Diagnostic}

Each query forms one row of the $N\times K$ cache responses, which the reassignment step aggregates into a single $K\times K$ class-relation matrix. This aggregation discards per-sample resolution and keeps only how classes relate across the whole bank, so the matrix cannot reorder or sharpen any individual prediction beyond the cache that produced it. As a label-free diagnostic instead,\footnote{``Label-free'' here means only that the descriptors use no evaluation labels.} we ask for which classes the debiased cache relations predict that retrieval is more reliable than a parametric head. For each class we define the reliability gap $g_c=\mathrm{acc}_{\mathrm{cache}}(c)-\mathrm{acc}_{\mathrm{zs}}(c)$ against cache-independent zero-shot CLIP~\cite{radford2021learning}, and predict it under cross-validation over disjoint classes from descriptors of the symmetrized debiased matrix $S$ (Eq.~\ref{eq:sym-affinity}). Table~\ref{tab:reliability} reports the cross-validated $R^2$ gain and a label-free sign accuracy, scored against a frequency, prototype-margin, and cache-confidence baseline and against two logit relation matrices, each from an independently seeded linear probe under the same masked reassignment. On the fine-grained CUB-200 and Food-101 the cache relations are the stronger matrix and call the correct reliability direction for $70\%$ of Food-101 and $63\%$ of CUB-200 classes ($p<0.01$, class-label permutation test). 
On ImageNet, the cache matrix no longer leads, and we report no sign accuracy there, where a single pre-trained logit probe is used.
The debiased cache relations thus give a per-class retrieval-reliability diagnostic, not a sharper predictor.

\begin{table}[t]
\centering
\small
\setlength{\tabcolsep}{3.2pt}
\begin{tabular}{lcccccc}
\hline
\hline
\multirow{2}{*}{Reference} & \multirow{2}{*}{$K$} & \multirow{2}{*}{Cache Acc} & \multicolumn{3}{c}{$R^2$ gain on $g_c$} & \multirow{2}{*}{Sign} \\
\cline{4-6}
 & & & \rule{0pt}{2ex}Cache & Logits A & Logits B & \\
\hline
CUB-200  & 200  & 0.75 & \textbf{0.040} & $-0.004$ & 0.000 & 0.63 \\
Food-101 & 101  & 0.84 & \textbf{0.227} & 0.011 & 0.037 & 0.70 \\
ImageNet & 1000 & 0.78 & 0.026 & \textbf{0.036} & -- & -- \\
\hline
\hline
\end{tabular}
\caption{Per-class cache-reliability prediction. The $R^2$-gain columns are cross-validated gains at predicting $g_c$ from the training-free cache matrix and two trained logits probes (A, B). Cache gains are significant under a permutation test (CUB-200 $p{=}0.0095$, others $p{=}0.0005$).}
\label{tab:reliability}
\end{table}

\section{Conclusion}

We presented Debiased Cache Hierarchy (DCH), a training-free method that builds class hierarchies from the retrieval behavior of a labeled visual memory bank, where classifier logits play no role. By suppressing the cache-selected source, aggregating the masked reassignment, debiasing it against the global cache prior, and applying average linkage, DCH summarizes the class relations implied by feature-space retrieval. On CIFAR-100, it recovers coarse semantic structure beyond top-1 predictions, raw cache confidence, and direct cache-to-hierarchy baselines. On ImageNet, DCH is strongest at the coarse artifact/organism split and leads the two published hierarchy baselines on five of the six WordNet NMI references.
On long-tailed iNaturalist21 memory, DCH exposes source activation as the cache sharpness moves toward its nearest-neighbor limit. As retrieval sharpens, starved source rows reactivate and order/class/phylum structure recovers, so full long-tailed memory supports hierarchy construction at an appropriate sharpness. This source-activation behavior is specific to retrieval source-selection, a step that fixed logits hierarchies do not perform without adding it.
Two protocol caveats remain. $\gamma$ must be chosen without hierarchy-label leakage, and target-side concentration should be read as a cache-competition diagnostic that does not by itself measure hierarchy quality. Characterizing this source-activation regime across more backbones and datasets is a natural direction for future work.

\bibliography{aaai2027}

@inproceedings{zhang2022tip,
  title={Tip-adapter: Training-free adaption of clip for few-shot classification},
  author={Zhang, Renrui and Zhang, Wei and Fang, Rongyao and Gao, Peng and Li, Kunchang and Dai, Jifeng and Qiao, Yu and Li, Hongsheng},
  booktitle={European conference on computer vision},
  pages={493--510},
  year={2022},
  organization={Springer}
}

@article{gao2024clip,
  title={Clip-adapter: Better vision-language models with feature adapters},
  author={Gao, Peng and Geng, Shijie and Zhang, Renrui and Ma, Teli and Fang, Rongyao and Zhang, Yongfeng and Li, Hongsheng and Qiao, Yu},
  journal={International journal of computer vision},
  volume={132},
  number={2},
  pages={581--595},
  year={2024},
  publisher={Springer US New York}
}

@inproceedings{udandarao2023sus,
  title={Sus-x: Training-free name-only transfer of vision-language models},
  author={Udandarao, Vishaal and Gupta, Ankush and Albanie, Samuel},
  booktitle={Proceedings of the IEEE/CVF International Conference on Computer Vision},
  pages={2725--2736},
  year={2023}
}

@inproceedings{zhang2023prompt,
  title={Prompt, generate, then cache: Cascade of foundation models makes strong few-shot learners},
  author={Zhang, Renrui and Hu, Xiangfei and Li, Bohao and Huang, Siyuan and Deng, Hanqiu and Qiao, Yu and Gao, Peng and Li, Hongsheng},
  booktitle={Proceedings of the IEEE/CVF conference on computer vision and pattern recognition},
  pages={15211--15222},
  year={2023}
}

@article{palumbo2025logits,
  title={From Logits to Hierarchies: Hierarchical Clustering made Simple},
  author={Palumbo, Emanuele and Vandenhirtz, Moritz and Ryser, Alain and Daunhawer, Imant and Vogt, Julia E},
  journal={Proceedings of Machine Learning Research},
  volume={267},
  pages={47545--47564},
  year={2025},
  publisher={PMLR}
}

@article{bilal2017convolutional,
  title={Do convolutional neural networks learn class hierarchy?},
  author={Bilal, Alsallakh and Jourabloo, Amin and Ye, Mao and Liu, Xiaoming and Ren, Liu},
  journal={IEEE transactions on visualization and computer graphics},
  volume={24},
  number={1},
  pages={152--162},
  year={2017},
  publisher={IEEE}
}

@article{ding2024calibrated,
  title={Calibrated cache model for few-shot vision-language model adaptation},
  author={Ding, Kun and Yu, Qiang and Zhang, Haojian and Meng, Gaofeng and Xiang, Shiming},
  journal={arXiv preprint arXiv:2410.08895},
  year={2024}
}

@inproceedings{bendou2025proker,
  title={Proker: A kernel perspective on few-shot adaptation of large vision-language models},
  author={Bendou, Yassir and Ouasfi, Amine and Gripon, Vincent and Boukhayma, Adnane},
  booktitle={Proceedings of the IEEE/CVF Conference on Computer Vision and Pattern Recognition},
  pages={25092--25102},
  year={2025}
}

@inproceedings{radford2021learning,
  title={Learning transferable visual models from natural language supervision},
  author={Radford, Alec and Kim, Jong Wook and Hallacy, Chris and Ramesh, Aditya and Goh, Gabriel and Agarwal, Sandhini and Sastry, Girish and Askell, Amanda and Mishkin, Pamela and Clark, Jack and others},
  booktitle={International conference on machine learning},
  pages={8748--8763},
  year={2021},
  organization={PMLR}
}

@article{oquab2024dinov2,
  title={DINOv2: Learning Robust Visual Features without Supervision},
  author={Oquab, Maxime and Darcet, Timoth{\'e}e and Moutakanni, Th{\'e}o and Vo, Huy and Szafraniec, Marc and Khalidov, Vasil and Fernandez, Pierre and Haziza, Daniel and Massa, Francisco and El-Nouby, Alaaeldin and others},
  journal={Transactions on Machine Learning Research Journal},
  year={2024}
}

@inproceedings{zhang2023starting,
  title={Starting from non-parametric networks for 3d point cloud analysis},
  author={Zhang, Renrui and Wang, Liuhui and Wang, Yali and Gao, Peng and Li, Hongsheng and Shi, Jianbo},
  booktitle={Proceedings of the IEEE/CVF Conference on Computer Vision and Pattern Recognition},
  pages={5344--5353},
  year={2023}
}

@article{silva2017improving,
  title={Improving performance of multiclass classification by inducing class hierarchies},
  author={Silva-Palacios, Daniel and Ferri, Cesar and Ram{\'\i}rez-Quintana, Mar{\'\i}a Jos{\'e}},
  journal={Procedia Computer Science},
  volume={108},
  pages={1692--1701},
  year={2017},
  publisher={Elsevier}
}

@article{helm2021inducing,
  title={Inducing a hierarchy for multi-class classification problems},
  author={Helm, Hayden S and Yang, Weiwei and Bharadwaj, Sujeeth and Lytvynets, Kate and Riva, Oriana and White, Christopher and Geisa, Ali and Priebe, Carey E},
  journal={arXiv preprint arXiv:2102.10263},
  year={2021}
}

@article{santurkarbreeds,
  title={Breeds: Benchmarks for subpopulation shift},
  author={Santurkar, Shibani and Tsipras, Dimitris and Madry, Aleksander},
  journal={arXiv preprint arXiv:2008.04859},
  year={2020}
}

@inproceedings{bossard14,
  title={Food-101--mining discriminative components with random forests},
  author={Bossard, Lukas and Guillaumin, Matthieu and Van Gool, Luc},
  booktitle={European conference on computer vision},
  pages={446--461},
  year={2014},
  organization={Springer}
}

@article{welinder_branson_mita_wah_schroff_belongie_perona_2010, 
  title={Caltech-UCSD Birds 200}, 
  abstractNote={Caltech-UCSD Birds 200 (CUB-200) is a challenging image dataset annotated with 200 bird species. It was created to enable the study of subordinate categorization, which is not possible with other popular datasets that focus on basic level categories (such as PASCAL VOC, Caltech-101, etc). The images were downloaded from the website Flickr and filtered by workers on Amazon Mechanical Turk. Each image is annotated with a bounding box, a rough bird segmentation, and a set of attribute labels.}, 
  publisher={California Institute of Technology}, 
  author={Welinder, Peter and Branson, Steve and Mita, Takeshi and Wah, Catherine and Schroff, Florian and Belongie, Serge and Perona, Pietro}, 
  year={2010}, 
  month={Sep}
}

@article{krizhevsky2009learning,
  title={Learning multiple layers of features from tiny images},
  author={Krizhevsky, Alex and others},
  year={2009}
}

@article{imagenet15russakovsky,
  title={Imagenet large scale visual recognition challenge},
  author={Russakovsky, Olga and Deng, Jia and Su, Hao and Krause, Jonathan and Satheesh, Sanjeev and Ma, Sean and Huang, Zhiheng and Karpathy, Andrej and Khosla, Aditya and Bernstein, Michael and others},
  journal={International journal of computer vision},
  volume={115},
  number={3},
  pages={211--252},
  year={2015},
  publisher={Springer}
}

@inproceedings{van2021benchmarking,
  title={Benchmarking representation learning for natural world image collections},
  author={Van Horn, Grant and Cole, Elijah and Beery, Sara and Wilber, Kimberly and Belongie, Serge and Mac Aodha, Oisin},
  booktitle={Proceedings of the IEEE/CVF conference on computer vision and pattern recognition},
  pages={12884--12893},
  year={2021}
}

@inproceedings{gadetsky2024let,
  title={Let Go of Your Labels with Unsupervised Transfer},
  author={Gadetsky, Artyom and Jiang, Yulun and Brbic, Maria},
  booktitle={International Conference on Machine Learning},
  pages={14382--14407},
  year={2024},
  organization={PMLR}
}

@inproceedings{manduchi2023tree,
  title={Tree variational autoencoders},
  author={Manduchi, Laura and Vandenhirtz, Moritz and Ryser, Alain and Vogt, Julia E},
  booktitle={Proceedings of the 37th International Conference on Neural Information Processing Systems},
  pages={54952--54986},
  year={2023}
}

@inproceedings{kobren2017hierarchical,
  title={A hierarchical algorithm for extreme clustering},
  author={Kobren, Ari and Monath, Nicholas and Krishnamurthy, Akshay and McCallum, Andrew},
  booktitle={Proceedings of the 23rd ACM SIGKDD international conference on knowledge discovery and data mining},
  pages={255--264},
  year={2017}
}

@inproceedings{liu2019large,
  title={Large-scale long-tailed recognition in an open world},
  author={Liu, Ziwei and Miao, Zhongqi and Zhan, Xiaohang and Wang, Jiayun and Gong, Boqing and Yu, Stella X},
  booktitle={Proceedings of the IEEE/CVF conference on computer vision and pattern recognition},
  pages={2537--2546},
  year={2019}
}

@inproceedings{Kang2020Decoupling,
title={Decoupling Representation and Classifier for Long-Tailed Recognition},
author={Bingyi Kang and Saining Xie and Marcus Rohrbach and Zhicheng Yan and Albert Gordo and Jiashi Feng and Yannis Kalantidis},
booktitle={International Conference on Learning Representations},
year={2020},
url={https://openreview.net/forum?id=r1gRTCVFvB}
}

@article{bullinaria2007extracting,
  title={Extracting semantic representations from word co-occurrence statistics: A computational study},
  author={Bullinaria, John A and Levy, Joseph P},
  journal={Behavior research methods},
  volume={39},
  number={3},
  pages={510--526},
  year={2007},
  publisher={Springer}
}

@inproceedings{tan2002selecting,
  title={Selecting the right interestingness measure for association patterns},
  author={Tan, Pang-Ning and Kumar, Vipin and Srivastava, Jaideep},
  booktitle={Proceedings of the eighth ACM SIGKDD international conference on Knowledge discovery and data mining},
  pages={32--41},
  year={2002}
}

\end{document}


\maketitle
\vspace{-20pt}

\section{Configuration and Reproducibility}
\label{sec:protocol-supp}

Unless noted, all results use the default cache sharpness $\gamma=5$, which the ImageNet case study adopts directly. On CIFAR-100, we additionally report a fine-cut result at the sharpness selected by held-out flat cache leaf accuracy ($\gamma=21$). For iNaturalist21, we sweep $\gamma$ to characterize how cache sharpness controls source activation, and we report the flat-cache-accuracy-selected sharpness ($\gamma=50$) alongside the default $\gamma=5$ diagnostic slice. All cache-derived methods are deterministic given the frozen features, the fixed memory bank, and average linkage, so we report single values for them, including the full-memory iNaturalist21 regime that uses all samples. We report mean$\pm$std only for stochastic settings. L2H-TURTLE is averaged over five training seeds, and the randomly subsampled iNaturalist21 regimes are averaged over five memory-sampling seeds.

\paragraph{Software.}
Experiments ran on 8 NVIDIA RTX 5880 GPUs (48GB) with CUDA 12.9 and the following library versions: PyTorch 2.9.1, torchvision 0.24.1, scikit-learn 1.8.0, SciPy 1.17.0, NumPy 1.26.4, and Pillow 12.0.0. 

\section{CIFAR-100 Additional Results}
\label{sec:cifar}

\subsection{Bootstrap Confidence Intervals}

We run a bootstrap audit to verify that the results are not driven by sampling idiosyncrasies in the drawn queries, but rather by properties of the model. We resample the train queries with replacement ($B=1000$, a nonparametric bootstrap), rebuild the evaluation on each resample, and report the 95\% percentile interval (2.5\% / 97.5\%) around each point estimate, at the paper's chosen $\gamma=5$. 
In this bootstrap, we care about whether the grouping decisions of the model are stable under resampling, so we evaluate at $K=20$ where those decisions are made. The $K=100$ leaf level is just the given fine-label anchor and cannot represent a clustering choice the way $K=20$ does, so we hold it fixed rather than bootstrap it.

\begin{table}[ht]
\centering
\small
\caption{CIFAR-100 DCH bootstrap confidence intervals at $\gamma=5$ with $B=1000$ (NMI/ARI/ACC at $K=20$; DP over the whole tree).}
\label{tab:cifar-bootstrap}
\begin{tabular}{lccc}
\toprule
Metric & Point & 2.5\% & 97.5\% \\
\midrule
NMI & 0.805 & 0.788 & 0.811 \\
ARI & 0.631 & 0.592 & 0.645 \\
ACC & 0.695 & 0.639 & 0.734 \\
DP & 0.727 & 0.701 & 0.752 \\
\bottomrule
\end{tabular}
\end{table}

The NMI interval is tight (\,[0.788, 0.811]\,) around the point estimate of 0.805, indicating the metric is stable across query resampling. ARI shows a wider band consistent with greater sensitivity of ARI to class-size imbalance under resampling.

\subsection{Cross-Backbone Full Metrics}

Table~\ref{tab:cifar-cross-backbone} compares Flat Acc, NMI ($K=20$), and DP across backbones with the values reported in the main paper. The three metrics capture leaf fidelity, coarse semantic grouping, and whole-tree structural quality, respectively, and each catches something the other two cannot. Reporting the combination of metrics can explore whether a backbone could nail Flat Acc while still producing a badly ordered tree (low DP).

\begin{table}[ht]
\centering
\small
\caption{CIFAR-100 cross-backbone DCH results at $\gamma=5$. Missing extended metrics are intentionally not inferred.}
\label{tab:cifar-cross-backbone}
\begin{tabular}{lccc}
\toprule
Backbone & Flat Acc & NMI ($K=20$) & DP \\
\midrule
CLIP-ViT/L14 & 0.670 & 0.622 & 0.697 \\
DINOv2 & 0.903 & 0.778 & 0.707 \\
DINOv2+CLIP & 0.903 & 0.805 & 0.727 \\
\bottomrule
\end{tabular}
\end{table}

DINOv2 alone already saturates Flat Acc (0.903, unchanged by fusion), so at the fine-class level CLIP adds nothing. Leaf separability is a solved problem for DINOv2 features. But NMI and DP keep rising with fusion (0.778 $\to$ 0.805 and 0.707 $\to$ 0.727): CLIP's features still contribute at the coarse-grouping and whole-tree level, information a Flat-Acc-only comparison would miss entirely. CLIP-ViT/L14 alone is the weak backbone on every axis (0.670 / 0.622 / 0.697), confirming it is a weaker standalone feature space rather than one that simply groups classes differently. 
L2H similarly builds on fused backbone representations, whose TURTLE backbone combines CLIP ViT-L/14 and DINOv2 features,  but reports the resulting gain only as a single aggregate number. This table is why we decompose it instead: separating Flat Acc, NMI ($K=20$), and DP shows exactly where fusion helps and where it doesn't, rather than asserting an unexplained overall improvement.
This is the case where the three metrics exist to catch: fusion's benefit is invisible in Flat Acc but real in NMI and DP.

\subsection{Gamma Sensitivity on CIFAR-100}

We report the full $\gamma$ sweep rather than selecting a single favorable operating point, since the best $\gamma$ depends on which metric you are optimizing for. If you want the strongest NMI/ARI/ACC ($K=20$), $\gamma=3$ is best. If you want the strongest DP, $\gamma=8$ is best. If you want the strongest Flat accuracy or metrics ($K=100$), a larger $\gamma$ keeps helping, up to $\gamma\in[21,25]$. No single $\gamma$ maximizes every column at once. The main paper fixes $\gamma=5$ as the hierarchy-reporting standard, a middle-ground point rather than the winner on any one column; $\gamma=21$ is used separately for the K100-tuned column, where sharper cache retrieval favors leaf/flat recovery.

\begin{table}[ht]
\centering
\small
\caption{CIFAR-100 gamma sensitivity. Flat accuracy and K100 metrics improve with sharper cache retrieval, while K20 hierarchy recovery is not maximized by the flat/leaf operating point.}
\label{tab:cifar-gamma}
\begin{tabular}{r c c ccc ccc}
\toprule
\multirow{2}{*}{$\gamma$} & \multirow{2}{*}{Flat} & \multirow{2}{*}{DP} & \multicolumn{3}{c}{$K=20$} & \multicolumn{3}{c}{$K=100$} \\
\cmidrule(lr){4-6} \cmidrule(lr){7-9}
 & & & NMI & ARI & ACC & NMI & ARI & ACC \\
\midrule
1  & 0.895 & 0.733 & 0.795 & 0.621 & 0.681 & 0.906 & 0.807 & 0.895 \\
2  & 0.899 & 0.737 & 0.803 & 0.633 & 0.692 & 0.908 & 0.813 & 0.899 \\
3  & 0.901 & 0.741 & 0.814 & 0.652 & 0.713 & 0.910 & 0.817 & 0.901 \\
4  & 0.902 & 0.727 & 0.801 & 0.623 & 0.685 & 0.911 & 0.820 & 0.902 \\
5  & 0.903 & 0.727 & 0.805 & 0.631 & 0.695 & 0.911 & 0.822 & 0.903 \\
6  & 0.906 & 0.712 & 0.793 & 0.618 & 0.688 & 0.913 & 0.826 & 0.906 \\
7  & 0.908 & 0.728 & 0.795 & 0.620 & 0.689 & 0.914 & 0.830 & 0.908 \\
8  & 0.909 & 0.758 & 0.803 & 0.598 & 0.652 & 0.915 & 0.832 & 0.909 \\
9  & 0.910 & 0.749 & 0.803 & 0.592 & 0.643 & 0.916 & 0.833 & 0.910 \\
10 & 0.911 & 0.747 & 0.787 & 0.548 & 0.602 & 0.917 & 0.835 & 0.911 \\
12 & 0.914 & 0.731 & 0.793 & 0.551 & 0.615 & 0.919 & 0.841 & 0.914 \\
15 & 0.917 & 0.741 & 0.793 & 0.571 & 0.634 & 0.922 & 0.846 & 0.917 \\
18 & 0.918 & 0.745 & 0.793 & 0.571 & 0.635 & 0.922 & 0.848 & 0.918 \\
21 & 0.921 & 0.706 & 0.777 & 0.557 & 0.616 & 0.923 & 0.852 & 0.921 \\
25 & 0.921 & 0.703 & 0.780 & 0.551 & 0.636 & 0.923 & 0.853 & 0.921 \\
30 & 0.920 & 0.689 & 0.768 & 0.523 & 0.606 & 0.922 & 0.851 & 0.920 \\
\bottomrule
\end{tabular}
\end{table}

\section{ImageNet-1K Additional Results}
\subsection{Results of WordNet and BREEDS references}
\label{sec:imagenet}

ImageNet-1K class order was checked through the dataset label loader and the generated WordNet taxonomy artifact before evaluation. WordNet and BREEDS references were used only after the DCH hierarchy was built: no WordNet information enters cache construction, reassignment, debiasing, or linkage.
The references are: artifact/organism ($K=2$), Entity-13, Entity-30, Living-17, Nonliving-26, and the bird subtree ($K=8$). Table~\ref{tab:imagenet-summary} supports the locked main-paper interpretation: DCH is not uniformly best against all cache variants, but it exceeds L2H-TURTLE on all six NMI references and has the highest minimum NMI across references.

\begin{table}[ht]
\centering
\small
\caption{ImageNet-1K NMI row summary across six WordNet/BREEDS references. Average rank is computed per reference with larger NMI ranked better.}
\label{tab:imagenet-summary}
\begin{tabular}{lccc}
\toprule
Method & Mean NMI & Minimum NMI & Average rank \\
\midrule
Cache-L2H($P$) & 0.481 & 0.002 & 8.33 \\
Cache-L2H($\log P$) & 0.505 & 0.166 & 7.33 \\
Raw & 0.663 & 0.004 & 2.83 \\
Log-Lift & 0.776 & 0.511 & 3.17 \\
Centroid Linkage & 0.503 & 0.003 & 6.67 \\
Confusion-Cache & 0.639 & 0.115 & 4.17 \\
Confusion-Centroid & 0.614 & 0.003 & 4.83 \\
L2H-TURTLE & 0.714 & 0.535 & 5.00 \\
DCH & 0.803 & 0.672 & 2.67 \\
\bottomrule
\end{tabular}
\end{table}

Table~\ref{tab:imagenet-summary} is about consistency, not just average performance. Several baselines post a reasonable mean NMI but collapse to near zero on at least one reference, e.g., Cache-L2H($P$) (mean 0.481, minimum 0.002), Centroid Linkage (mean 0.503, minimum 0.003), Confusion-Centroid (mean 0.614, minimum 0.003), whose average is propped up by the easy references while they fail outright on a hard one. DCH's mean (0.803) and minimum (0.672) stay close together, meaning it holds up across all six references rather than winning on average by being carried by one or two. 

\begin{table}[ht]
\centering
\small
\caption{ImageNet-1K full metrics for DCH and L2H-TURTLE. WordNet/BREEDS references are post-hoc evaluation targets only.}
\label{tab:imagenet-full-metrics}
\begin{tabular}{llrrrr}
\toprule
Method & Reference & NMI & ARI & ACC & LP \\
\midrule
DCH & Artifact/organism & 0.930 & 0.966 & 0.991 & 0.991 \\
DCH & Entity-13 & 0.672 & 0.356 & 0.477 & 0.488 \\
DCH & Entity-30 & 0.803 & 0.458 & 0.546 & 0.583 \\
DCH & Living-17 & 0.916 & 0.686 & 0.691 & 0.765 \\
DCH & Nonliving-26 & 0.807 & 0.396 & 0.606 & 0.635 \\
DCH & Bird subtree & 0.691 & 0.597 & 0.780 & 0.814 \\
\midrule
L2H-TURTLE & Artifact/organism & 0.697 & 0.793 & 0.945 & 0.945 \\
L2H-TURTLE & Entity-13 & 0.656 & 0.461 & 0.604 & 0.635 \\
L2H-TURTLE & Entity-30 & 0.735 & 0.388 & 0.558 & 0.583 \\
L2H-TURTLE & Living-17 & 0.894 & 0.651 & 0.735 & 0.765 \\
L2H-TURTLE & Nonliving-26 & 0.765 & 0.338 & 0.548 & 0.596 \\
L2H-TURTLE & Bird subtree & 0.535 & 0.255 & 0.525 & 0.661 \\
\bottomrule
\end{tabular}
\end{table}

However, the NMI-only summary in Table~\ref{tab:imagenet-summary} cannot show the detailed comparison of DCH and L2H-TURTLE. We present table~\ref{tab:imagenet-full-metrics} and then break the comparison to L2H-TURTLE, the strongest baseline, down by reference and by metric, and show the DCH advantage is not uniform. DCH wins decisively at the coarsest split (Artifact/organism: NMI 0.930 vs.\ 0.697) and sweeps every metric on Nonliving-26 and the bird subtree. But at Entity-13, L2H-TURTLE wins ARI/ACC/LP (0.461/0.604/0.635 vs.\ 0.356/0.477/0.488) despite losing NMI, and at Entity-30 and Living-17, L2H-TURTLE edges out ACC specifically while losing NMI/ARI. 

\subsection{Visualization of ImageNet under Artifact/organism protocol}

\begin{figure}[ht]
    \centering
    \includegraphics[width=\linewidth]{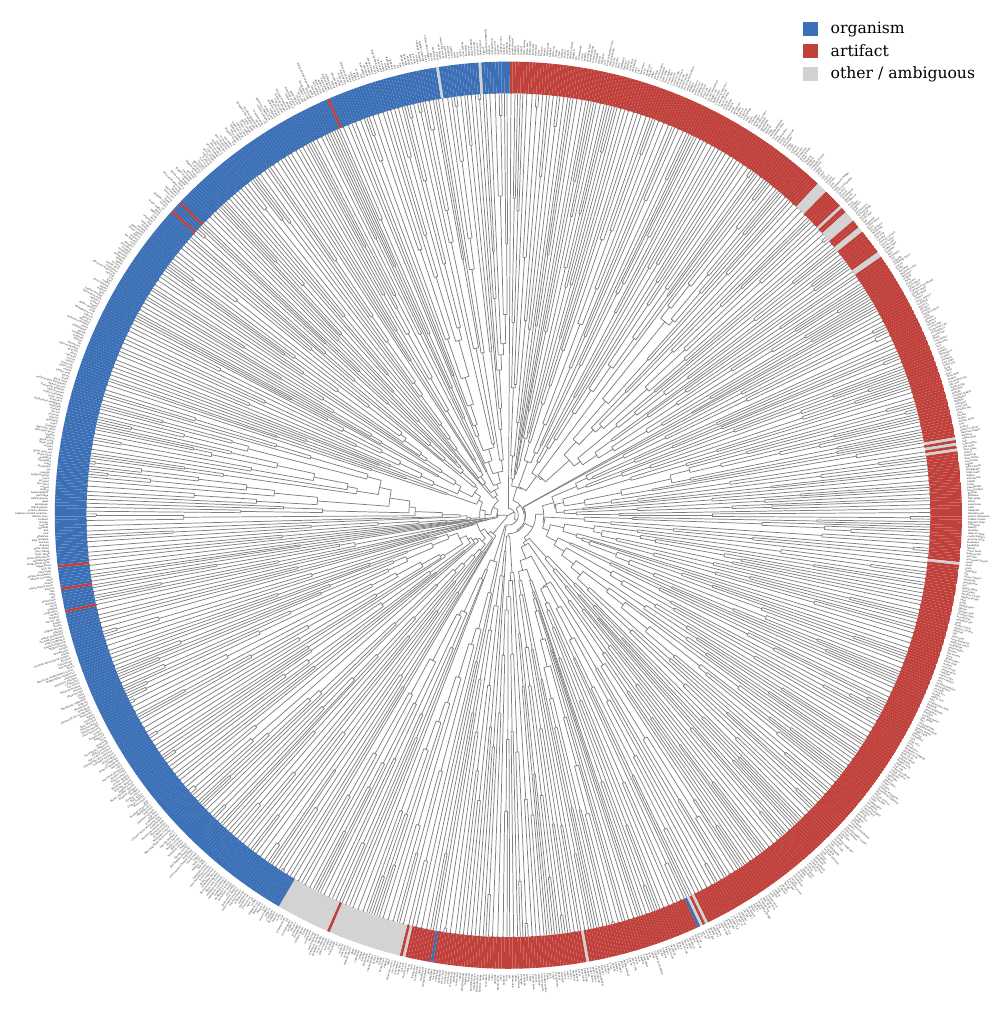}
    \caption{Circular dendrogram of the DCH-induced ImageNet-1K hierarchy (1000 leaves) at $\gamma=5$. Outer ring color indicates the ground-truth organism/artifact/other-ambiguous split used as the coarsest ($K=2$) evaluation reference in Table~\ref{tab:imagenet-full-metrics}.}
    \label{fig:imagenet-dendrogram}
\end{figure}

Figure~\ref{fig:imagenet-dendrogram} shows the full DCH-induced hierarchy over all 1000 ImageNet-1K leaves as a circular dendrogram, with the outer ring colored by the ground-truth, which is the same $K=2$ reference scored in Table~\ref{tab:imagenet-full-metrics}. The two classes resolve into two large, almost fully contiguous arcs, with only a handful of interleaved leaves (a few red streaks inside the blue arc, one mixed blue/red segment, and a small cluster of gray other/ambiguous leaves), consistent with the near-perfect Artifact/organism scores in Table~\ref{tab:imagenet-full-metrics} (NMI 0.930, ARI 0.966, ACC 0.991, LP 0.991). 

This figure is the full 1000-leaf dendrogram behind the qualitative excerpt shown as Figure 1 in the main paper which is a cropped zoom-in on one region of this same tree. Zooming into leaf order here surfaces the same kind of pairing: snorkel sits directly next to scuba diver, and bald eagle sits directly next to bolo tie. The first pair is an intuitive visual/semantic match (underwater diving gear, shared blue-water context). The second is not semantically related at all, but it is visually explainable: ImageNet bolo tie photos commonly show a tie with an eagle-head clasp, so the features of backbone for ``bolo tie" and ``bald eagle" sit close together, whether or not the two categories are related.
What this shows is what leaf adjacency in the tree actually encodes: it is not the ground-truth label structure, but which class the backbone
(DINOv2/CLIP) features treat as nearest neighbors. If you mask out the true label for an image, the adjacent leaf in the tree is the model's implicit next-best guess. Reading the tree this way exposes exactly where that proxy is right for the right reason (snorkel/scuba) and right for the wrong reason (bald eagle/bolo tie).

\section{iNaturalist21 Source Activation and Long-Tail Audit}
\label{sec:inat}

The iNaturalist21 study operates at the family level under three memory regimes: capped memories with at most 300 or 1000 samples per family (mpf300 and mpf1000) and full memory. Capped-memory summaries use seeds 0, 1, 2, 3, and 42 where available; full memory is deterministic in the inspected grid. The taxonomy references are order, class, and phylum.

\begin{table}[ht]
\centering
\small
\caption{iNaturalist21 source-activation sweep. Flat accuracy is family-level cache accuracy. Empty is the percentage of source rows with no selected query.}
\begin{tabular}{llcrrrr}
\toprule

\multirow{2}{*}{Regime} & \multirow{2}{*}{$\gamma$} & \multirow{2}{*}{Flat}& \multirow{2}{*}{Empty} & \multicolumn{3}{c}{NMI}  \\
\cmidrule(lr){5-7}
 & &  &  & Order & Class & Phylum  \\
\midrule
mpf300 & 1 & 0.472 & 14.832 & 0.672 & 0.711 & 0.776  \\
mpf300 & 3 & 0.512 & 8.123 & 0.687 & 0.733 & 0.751  \\
mpf300 & 5 & 0.551 & 4.261 & 0.698 & 0.703 & 0.696  \\
mpf300 & 10 & 0.618 & 1.324 & 0.723 & 0.679 & 0.637  \\
mpf300 & 20 & 0.692 & 0.181 & 0.735 & 0.679 & 0.641 \\
mpf300 & 50 & 0.757 & 0.000 & 0.732 & 0.667 & 0.664  \\
\midrule
mpf1000 & 1 & 0.530 & 60.725 & 0.486 & 0.602 & 0.588  \\
mpf1000 & 3 & 0.575 & 45.403 & 0.568 & 0.600 & 0.746 \\
mpf1000 & 5 & 0.606 & 31.260 & 0.642 & 0.647 & 0.710 \\
mpf1000 & 10 & 0.667 & 11.768 & 0.711 & 0.690 & 0.681\\
mpf1000 & 20 & 0.739 & 2.285 & 0.745 & 0.707 & 0.651 \\
mpf1000 & 50 & 0.811 & 0.054 & 0.743 & 0.703 & 0.710 \\
\midrule
full & 1 & 0.050 & 99.909 & 0.000 & 0.000 & 0.000 \\
full & 3 & 0.100 & 99.365 & 0.000 & 0.000 & 0.000 \\
full & 5 & 0.277 & 91.024 & 0.007 & 0.000 & 0.000 \\
full & 10 & 0.658 & 38.441 & 0.529 & 0.402 & 0.000 \\
full & 20 & 0.779 & 7.253 & 0.765 & 0.758 & 0.742  \\
full & 50 & 0.858 & 0.453 & 0.771 & 0.710 & 0.783  \\
\bottomrule
\end{tabular}
\end{table}

Low $\gamma$ produces broad count/density-dominated responses and many empty source rows, especially under full memory. Increasing $\gamma$ localizes retrieval and reactivates source rows. Taxonomy recovery is source activation plus cut-level recovery, whose order, class, phylum, and kingdom cuts respond differently to the same activation curve.